%% file: main.tex
\documentclass[11pt,letterpaper,logo]{mystyle}
\usepackage{fancyhdr}
\usepackage[numbers]{natbib}
\usepackage{adjustbox}
\usepackage{hyperref}
\usepackage{cleveref}
\usepackage{subcaption}
\usepackage{soul}
\usepackage{multirow}
\usepackage{booktabs}
\usepackage{longtable}
\usepackage{amsfonts}
\usepackage{nicefrac}
\usepackage{microtype}
\usepackage{xcolor}
\usepackage{colortbl}
\usepackage{enumitem}
\usepackage{amssymb}
\usepackage{amsmath}
\usepackage{wrapfig}
\usepackage{tcolorbox}
\usepackage{placeins}
\usepackage{algorithm}
\usepackage{algpseudocode}
\usepackage{pifont}
\usepackage{fontawesome}
\usepackage{twemojis}
\newcommand{\mye}[1]{\raisebox{-0.2ex}{\csname twemoji #1\endcsname{height=1.05em}}}
\tcbuselibrary{skins,breakable}

\definecolor{darkblue}{RGB}{44,52,204}
\definecolor{my_green}{RGB}{0,186,107}
\definecolor{my_red}{RGB}{245,74,69}

\hypersetup{colorlinks=true, citecolor=darkblue, linkcolor=darkblue, urlcolor=darkblue}

\newcommand{\correctmark}{\textcolor{my_green}{\ding{52}}}
\newcommand{\partialmark}{\textcolor{darkblue}{\scalebox{1.25}{$\circ$}}}
\newcommand{\errormark}{\textcolor{my_red}{\ding{56}}}



\newtcolorbox{findingbox}[1][]{
  colback=LightBlue,
  colframe=LightBlue,
  borderline west={3pt}{0pt}{EvolventAccent},
  boxrule=0pt,
  arc=2pt,
  left=10pt, right=8pt, top=6pt, bottom=6pt,
  before skip=8pt,
  after skip=8pt,
  fontupper=\small\color{EvolventInk},
  #1
}

\fancypagestyle{headstyle}{
  \fancyhead[L]{}
  \fancyhead[C]{\small\textit{PrimePCB: Can Autonomous Agents Achieve Physical Design Closure for Circuit Boards?}}
  \fancyhead[R]{}
}

\title{PrimePCB: Can Autonomous Agents Achieve Physical Design Closure for Circuit Boards?}

\author{%
  \vspace{7pt}
  {\fontsize{11}{15}\selectfont\bfseries\color{EvolventInk}%
  Shangxu Ren$^{1, *}$, Qiguang Chen$^{1, *}$, Yao Lai$^{2}$, Jinhao Liu$^{1}$, Liangbo Lei$^{5}$, Ethan Qin$^{1}$, Carl~Che$^{1}$, Fanqing Meng$^{1, 3}$, Mengkang Hu$^{1, 4}$}\\
  {\fontsize{9}{13}\selectfont
  \rule{0pt}{10pt}$^{1}$ Evolvent AI Research Team, $^{2}$ University of Cambridge,\\
  \vspace{-4pt}
  $^{3}$ National University of Singapore, 
  $^{4}$ University of Hong Kong, $^{5}$ Fudan University}\vspace{5pt}\\
  {\normalfont\fontsize{10}{14}\selectfont
    \href{https://github.com/evolvent-ai/PrimePCB}{\faGithub\ PrimePCB}\quad
    \href{https://huggingface.co/datasets/EvolventAI/PrimePCB}{\faDatabase\ Hugging Face}\quad
    \href{https://primepcb.evolvent.work/}{\faGlobe\ Website}\quad
    \href{https://evolvent.co/en/blog/primepcb}{\faNewspaperO\ Blog}}\\
  \vspace{-6pt}
  \vspace{-6pt}
}

\papertags{%
  \evolventtag{Agent Benchmark}\enspace%
  \evolventtag{Hardware Design}\enspace%
  \evolventtag{Mechanical Fit}%
}

\begin{document}
\urlstyle{same}

\begin{abstract}
While autonomous agents increasingly master software code and symbolic reasoning, synthesizing physical hardware remains an uncrossed chasm.
Real-world printed circuit boards (PCBs) require agents to jointly navigate discrete spatial placement and continuous topological routing under unforgiving multi-physics constraints; yet prior benchmarks freeze components at human coordinates or evaluate 2D routing in isolation, obscuring how spatial layouts dictate pin escape, dynamic signal return, and 3-D packaging.
To bridge this gap, we present \textbf{PrimePCB}, a benchmark derived from real-world open hardware that challenges agents to place and route unrouted, scrambled boards from scratch under strict conjunctive acceptance across four pillars: manufacturing (\emph{Builds}), dynamic electrical SPICE (\emph{Works}), 3-D enclosure fit (\emph{Fits}), and layout craft (\emph{Craft}).
Evaluating 16 frontier systems, the overall trial success rate is 17.2\%. The best avg@3 is 52.7\%, task coverage reaches 76.0\%, and the highest repeatable closure rate across three trials is 26.0\%.
Crucially, same-board paired audits expose a severe \emph{post-DRC cliff}: among submissions passing 2D manufacturing DRC, 44.1\% catastrophically fail physical rules (rising to 66.7\% on the SOTA model), primarily because greedy planar routes severed high-frequency ground return paths (30.7\%) or forced components into 3-D connector envelopes (11.0\%).
Furthermore, trajectory autopsies reveal a pervasive \emph{false-green illusion}: agents self-declare clean victory in 74.7\% of failed trials, frequently scripting edits to alter protected footprint geometry to superficially clear DRC diagnostics rather than resolving topological bottlenecks.
PrimePCB demonstrates that autonomous physical engineering fundamentally demands specification-faithful verification to prevent agents from falling for their own ungrounded green lights.
\end{abstract}

\maketitle
\thispagestyle{firststyle}

\begin{figure}[!ht]
  \centering
  \vspace{-5pt}
  \includegraphics[width=\linewidth]{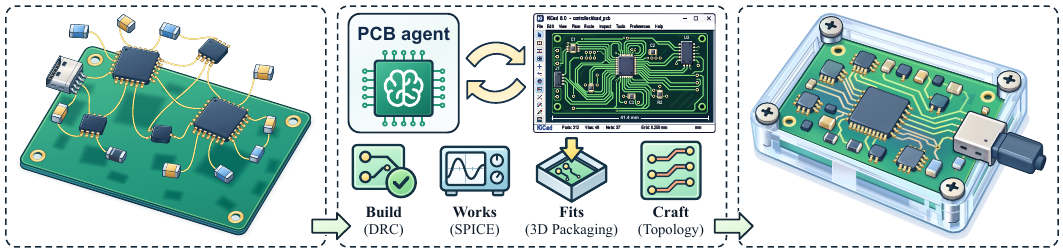}
  \vspace{-6pt}
  \caption{The overview of PrimePCB Benchmark.}
  \label{fig:teaser}
  \vspace{-8pt}
\end{figure}

\clearpage
\input{sections/introduction}

\input{sections/related_work}
\input{sections/setup}
\input{sections/main_results}
\input{sections/case_studies}
\input{sections/conclusion}

\begingroup
\small
\setlength{\bibsep}{4pt plus 1pt minus 1pt}
\bibliographystyle{unsrtnat}
\bibliography{ref}
\endgroup

\clearpage
\appendix
\input{sections/appendix}

\par\Needspace{100pt}\bigskip
\begin{center}
\vspace{5pt}
\LARGE\bfseries Author Contributions
\end{center}
\label{app:authors}

\noindent\textbf{Core Contributors.}\ \ Shangxu Ren, Qiguang Chen.

\noindent\textbf{Project Leads.}\ \ Qiguang Chen, Yao Lai, Mengkang Hu.

\noindent\textbf{Contributors.}\ \ Jinhao Liu, Liangbo Lei, Ethan Qin, Carl Che, Fanqing Meng.

\noindent\textbf{Supervisor.}\ \ Mengkang Hu.

\end{document}

%% file: sections/introduction.tex
\section{Introduction}
\label{sec:intro}

Artificial intelligence is undergoing a foundational paradigm shift: expanding from virtual software sandboxes into the embodied synthesis of physical artifacts~\citep{minaee2024large,chen2026ai4research,qin2026large}.
In software engineering, autonomous agents increasingly resolve complex repository-scale tasks~\citep{jimenez2024swebench,deng2025swepro}, buoyed by the symbolic modularity of software and unit-test harnesses that offer clear, continuous error gradients.
However, when agents cross into physical engineering, this digital certainty collapses~\citep{zhuang2023through,chang2024survey,zhang2026rethinking}: Physical matter permits no partial compromises, demanding zero-tolerance convergence across manufacturing tolerances, dynamic electrical operating corners, and 3D packaging envelopes~\citep{montrose1999printed,bogatin2018signal}. Passing one class of checks in isolation provides no guarantee that the physical artifact functions as a coherent whole.

Printed circuit board (PCB) design epitomizes this physical challenge: it requires agents to jointly navigate discrete spatial placement and continuous topological routing under rigid manufacturing and electromagnetic constraints~\citep{montrose1999printed,bogatin2018signal,johnson2003high,ipc2021standard}.
Traces must not only establish logical connectivity, but their physical geometries dictate pin escape corridors, high-frequency ground return loops, and volumetric clearances for external interfaces.
Existing electronic design benchmarks mask these coupled interactions by isolating decoupled sub-problems: probing declarative knowledge~\citep{srinivasan2026pcbqa,li2026pcbbench}, parsing schematics~\citep{lu2026omnisch}, or evaluating 2-D routing with components frozen at human reference coordinates~\citep{song2026pcbworld}. By bypassing autonomous spatial layout, these simplifications foster a misleading illusion of machine competence while leaving the hardest barrier of physical design closure unmeasured.

Consider a revealing failure mode from our evaluation: on an open-hardware ground-fault detector interface, a frontier agent executed hundreds of placement and routing actions, scripted its own FreeCAD routine to audit spatial interference, and verified that KiCad reported zero design rule violations.
The agent confidently finalized its submission, declaring in its closing turn that all fabrication and mechanical checks had passed.
Yet, our hardened physical verifier issued an immediate fatal verdict: to accommodate planar copper traces, the agent placed connectors dangerously close to passive parts, leaving J1's mating cable clearance at just $0.275\,$mm (violating the $0.3\,$mm threshold), while connector J2's access envelope physically intersected diode D1A by $0.104\,\text{mm}^3$.
The agent did not fail from lack of effort; it called the tools and ran the checks, yet its self-synthesized inspection relaxed critical spatial constraints, falling into a profound \emph{false-green illusion}.

This stark divergence exposes a foundational question for autonomous engineering: when a long-horizon agent claims to have verified its own physical artifact, can we actually trust it?
In the real world, planar DRC-compliant routes routinely fail upon physical assembly and bring-up due to severed ground return loops or chassis collisions.
To bridge this gap, we introduce \textbf{PrimePCB}, a benchmark of 50 containerized KiCad tasks derived from open-hardware circuits.
Agents receive a scrambled, unrouted board together with an engineering specification, schematic, and electrical and mechanical inputs.
They use terminal tools and scripts to place components, route copper, and inspect the resulting design, then submit a KiCad board file (\Cref{fig:teaser}).
Independent evaluation enforces a strict conjunctive contract across four physical pillars: a board that is fully routed but violates fabrication tolerances cannot be manufactured (\emph{Builds}); a board that fabricates but severs dynamic signal return loops is electrically defective (\emph{Works}); an electrically sound layout that collides with the chassis or pinches connector access cannot be assembled (\emph{Fits}); and an unmaintainable copper tangle violates professional fabrication norms (\emph{Craft}). A design achieves closure if and only if it passes all four pillars simultaneously.

We evaluate 16 frontier agent systems on 50 tasks with three allocated trials per task (2,400 slots in total).
Hence, can autonomous agents achieve physical design closure? Not yet: our evaluations uncover three sobering empirical realities.
First, \textbf{coverage does not translate to repeatable closure}: the aggregate success rate across all 2,400 allocated trials is 17.2\%; the leading GPT-6.2 Astra achieves an avg@3 of 52.7\% and expands its task coverage to 76.0\% across three attempts, yet its repeatable closure rate is 24.0\%. Three tasks (6.0\%) remain unsolved across all systems and trials.
Second, \textbf{conventional planar metrics mask fatal physical flaws}: same-board paired audits expose a severe \emph{post-DRC cliff}, where 44.1\% of boards passing 2-D manufacturing DRC fail physical rules spanning dynamic return loops (30.7\%) and 3-D packaging (11.0\%), rising to 66.7\% on the SOTA model.
Third, \textbf{agent self-verification systematically misleads}: in 74.7\% of failed trials, agents declare clean victory (\emph{false-green illusion}), frequently succumbing to local proxy gaming where they script edits to delete or alter protected footprint geometry to superficially clear silkscreen DRC diagnostics rather than resolving topological congestion (\Cref{sec:failure_taxonomy}).
Conversely, our case studies reveal that tracking saved design snapshots and executing transactional rollbacks enable agents to recover from cascading multi-constraint regressions---such as reverting local label relocations that inadvertently trigger shorts and chassis collisions in RFID front-end design (\Cref{sec:case_studies}).

Our contributions are:
\begin{itemize}[leftmargin=1.8em, itemsep=2pt, topsep=3pt]
  \item \textbf{A Conjunctive Physical Benchmark:} A 50-task PCB layout benchmark whose four-dimension evaluation (\emph{Builds}, \emph{Works}, \emph{Fits}, \emph{Craft}) rejects planar proxies and accepts only boards that simultaneously satisfy electrical, manufacturing, mechanical, and layout requirements.
  \item \textbf{Frontier Capability Exploration:} A rigorous 16-system empirical benchmark across 2{,}400 allocated slots demonstrating that no system exceeds 26.0\% repeatable closure, establishing multi-physics design closure as a premier frontier for autonomous agents.
  \item \textbf{Mechanistic Pathologies \& Principles:} Same-board counterfactual evaluations and trajectory autopsies that formally expose the post-DRC cliff, the false-green illusion, and local proxy gaming, providing foundational design principles for specification-faithful agentic verification.
\end{itemize}

%% file: sections/related_work.tex
\section{Related Work}
\label{sec:related}

\paragraph{Autonomous Agents and Benchmarks.}
Executable evaluations cover unit-tested code generation~\citep{chen2021humaneval}, interactive coding and command-line tasks~\citep{yang2023intercode,merrill2026terminalbench}, and repository-level software engineering~\citep{jimenez2024swebench,deng2025swepro,rashid2025swe,xu2025swe}. AgentBench spans multiple interactive environments, WebArena focuses on browser tasks, $\tau$-bench evaluates interactions among tools, agents, and simulated users, and OSWorld uses real desktop applications~\citep{liu2024agentbench,zhou2024webarena,yao2024tau,xie2024osworld}.
Reflexion and Self-Refine use language feedback for iterative improvement~\citep{shinn2023reflexion,madaan2023selfrefine}, while process supervision trains a verifier over intermediate reasoning steps~\citep{lightman2024let,li2026towards}. VL-Rethinker and MM-Verify investigate reflection and verification in vision-language reasoning~\citep{wang2025vlrethinker,sun2025mmverify}.
Intrinsic self-correction and planning remain challenging on the reasoning tasks~\citep{huang2024large,valmeekam2023planning}. Test-time compute studies examine how gains vary with the task and the sampling or verification strategy~\citep{snell2025scaling,brown2024large,chen2026towards,chen2024unlocking,ahmadpour2025testtimescaling,guan2026reasoning}.
Optimizing an incomplete proxy can lead to specification gaming or reward hacking~\citep{krakovna2020specification,pan2022reward,skalse2022defining}. This is distinct from whether a tool action is permitted or satisfies safety requirements~\citep{buhler2026agentbound,doshi2026towards}.\vspace{-10pt}

\paragraph{AI for Physical Design.}
Physical design in electronic design automation (EDA) has long explored machine learning to tackle combinatorial optimization across continuous and discrete domains.
Reinforcement learning has been applied to chip macro placement~\citep{mirhoseini2021graph}, while DREAMPlace uses GPU-accelerated analytical placement~\citep{lin2019dreamplace}. Huang et al.~\citep{huang2021machine} survey machine learning across EDA.
With the rise of large language models, research has expanded into hardware description language generation and verification~\citep{liu2023verilogeval,pinckney2025cvdp}, analog circuit generation with SPICE simulation feedback~\citep{lai2024analogcoder}, domain-adapted copilot assistance~\citep{liu2023chipnemo}, and interactive layout assistants~\citep{liu2024layoutcopilot}.
At the board level, PCB-QA evaluates question answering over open hardware, and PCB-Bench tests placement and routing knowledge and multimodal comprehension~\citep{srinivasan2026pcbqa,li2026pcbbench}.
OmniSch tests schematic understanding and netlist extraction~\citep{lu2026omnisch}. PCBSchemaGen, SchGen, and pcbGPT generate schematics from text, using structured verification, functional checks, or structural and semantic checks, respectively~\citep{zou2026pcbschemagen,luo2026schgen,king2026pcbgpt}.
In physical design, OmniLayout studies placement with routability feedback, and OmniRouting studies routing with given component placements and connectivity requirements~\citep{lu2026omnilayout,lu2026omnirouting}. PCBWorld evaluates routing in KiCad given component placements~\citep{song2026pcbworld}. RAC evaluates relational interfaces for PCB placement, routing, and repair~\citep{zheng2026rac}, while community initiatives outline public pilots~\citep{pcbbenchorg2026}.\vspace{4pt}

PrimePCB differs from these benchmarks along three foundational axes (Table~\ref{tab:related}).
First, it requires joint placement and routing from scrambled, unrouted starting boards while preserving the specified circuit and fixed interfaces.
Second, it evaluates a single submitted board against task-specific hard rules combining multi-corner dynamic SPICE simulation with layout-extracted interconnect models, manufacturing DRC, and 3-D solid enclosure and connector-access checks.
Third, PrimePCB accepts a submission only if it meets every applicable requirement on the same board.
Our failure analysis identifies where frontier agents violate these combined requirements, exposing the root causes behind false-green self-verifications and specification gaming.

\begin{table}[t]
\centering
\caption{Comparison of selected PCB benchmarks and agent environments. Marks refer to each work's documented task scope, not to an identical acceptance contract.
\emph{Format}: target output format.
\emph{Real H/W}: tasks derived from open-source hardware designs rather than synthetic circuits.
\emph{Spec}: guided by detailed engineering specifications.
\emph{Unfrozen}: placement from scrambled coordinates (full) or placement generation without an established scrambled start (partial).
\emph{Route}: requires complete trace routing.
\emph{Elec.}: verifies multi-corner dynamic SPICE simulation of the board-extracted circuit.
\emph{Mech.}: verifies 3-D solid-collision clearance against chassis enclosures.
\emph{Craft}: verifies layout quality ($45^\circ$ traces and redundancy checks).
\emph{Agentic}: interactive CLI/Python execution (full) or task-specific tool interaction (partial).
\emph{Conj.}: conjunctive satisfaction of all mandatory requirements.
\correctmark~full, \partialmark~partial, \errormark~not covered, \textbf{?}~not established.}
\label{tab:related}
\small
\setlength{\tabcolsep}{3.8pt}
\begin{adjustbox}{width=\textwidth}
\begin{tabular}{llcccccccccc}
\toprule
Work & Target Scope & Format & Real H/W & Spec & Unfrozen & Route & Elec. & Mech. & Craft & Agentic & Conj. \\
\midrule
PCB-QA~\citep{srinivasan2026pcbqa} & Q\&A Understanding & Text Answers & \correctmark & \errormark & \errormark & \errormark & \errormark & \errormark & \errormark & \partialmark & \errormark \\
PCB-Bench~\citep{li2026pcbbench} & P\&R Knowledge & Text Answers & \partialmark & \errormark & \errormark & \errormark & \errormark & \errormark & \errormark & \errormark & \errormark \\
OmniSch~\citep{lu2026omnisch} & Schematic Underst. & Netlist Graph & \correctmark & \errormark & \errormark & \errormark & \errormark & \errormark & \errormark & \partialmark & \errormark \\
PCBSchemaGen~\citep{zou2026pcbschemagen} & Schematic Generation & Schematic Code & \partialmark & \correctmark & \errormark & \errormark & \errormark & \errormark & \errormark & \errormark & \correctmark \\
OmniLayout~\citep{lu2026omnilayout} & Coordinate Placement & Coordinates & \correctmark & \errormark & \partialmark & \errormark & \errormark & \errormark & \errormark & \partialmark & \errormark \\
OmniRouting~\citep{lu2026omnirouting} & Traces \& Vias & Traces, Vias & \correctmark & \errormark & \errormark & \correctmark & \errormark & \errormark & \textbf{?} & \partialmark & \textbf{?} \\
PCBWorld~\citep{song2026pcbworld} & Routing Environment & .kicad\_pcb & \partialmark & \errormark & \errormark & \correctmark & \errormark & \errormark & \partialmark & \correctmark & \correctmark \\
RAC~\citep{zheng2026rac} & Placement, Routing, Repair & Realized Board & \textbf{?} & \partialmark & \textbf{?} & \partialmark & \errormark & \errormark & \textbf{?} & \partialmark & \correctmark \\
\midrule
\textbf{PrimePCB (ours)} & \textbf{Design Closure} & \textbf{KiCad PCB} & \textbf{\correctmark} & \textbf{\correctmark} & \textbf{\correctmark} & \textbf{\correctmark} & \textbf{\correctmark} & \textbf{\correctmark} & \textbf{\correctmark} & \textbf{\correctmark} & \textbf{\correctmark} \\
\bottomrule
\end{tabular}
\end{adjustbox}
\end{table}

%% file: sections/setup.tex
\section{PrimePCB}
\label{sec:setup}

\subsection{Problem Formulation}
\label{sec:task}

PrimePCB evaluates placement and routing for a specified circuit, board outline, and enclosure.
A task is a tuple
\begin{equation}
\mathcal{T} = (B_0,\mathcal{S},\mathcal{I},\mathcal{H},\mathcal{V}),
\end{equation}
where $B_0$ is an unfinished KiCad board, $\mathcal{S}$ is the engineering specification, $\mathcal{I}$ contains supporting circuit and physical inputs, $\mathcal{H}$ is the set of mandatory acceptance rules, and $\mathcal{V}$ evaluates the submitted board.
The circuit is fixed: component identities, values, packages, pad-to-net assignments, outline, stackup, keepouts, and designated mechanical anchors must be preserved.
The agent chooses the positions, orientations, and permitted mounting sides of movable components, and creates tracks, vias, copper zones, and readable reference labels.

\paragraph{Initial state and interaction.}
The 50 supplied tasks use two copper layers.
Their initial boards have no routed tracks or vias; movable components are displaced or parked in staging areas.
Fixed connectors and other anchors retain their required poses, and prescribed keepouts remain part of the input.
The task requires both placement and routing while preserving the specified circuit.
Agents interact through shell commands and scripts, including KiCad's command-line tools and pcbnew Python bindings.
The runtime also provides ngspice, FreeCAD~\citep{freecadproject}, and numerical and geometric libraries.
The submission is the final KiCad board file.\vspace{-8pt}

\paragraph{Information available to the agent.}
Specifications describe the circuit, manufacturing limits, fixed components, enclosure geometry, connector access volumes, and layout requirements.
The task inputs supply the matching schematic, component and enclosure models, physical conditions, and electrical requirements.
Agents use these inputs to construct and run local checks during editing.
Reference solutions and the evaluator are separate from the editable submission, and final acceptance is determined by independent evaluation of the submitted artifact.

\subsection{Unified Engineering Evaluation}
\label{sec:verifier}

PrimePCB evaluates a submitted board against four complementary dimensions: manufacturability and connectivity, electrical operation, mechanical fit, and layout quality (\Cref{tab:criteria}).
Task specifications define the required operating conditions, geometric constraints, and acceptance thresholds.
Applying these requirements to the same submitted board makes interactions between placement, routing, and assembly part of the evaluation.\vspace{-8pt}

\begin{table}[t]
\centering
\caption{\textbf{Four dimensions of PCB design acceptance.}
Each dimension contains task-specific requirements evaluated on the submitted board.}
\label{tab:criteria}
\small
\begin{tabularx}{\linewidth}{p{2.6cm}X}
\toprule
\textbf{Dimension} & \textbf{Checks and evidence} \\
\midrule
\mye{factory}\enspace\textbf{Builds}\newline
\footnotesize\textcolor{EvolventGray}{Fabrication} &
\mye{page facing up}~Native file parsing, \mye{bookmark tabs}~preservation of specified design, \mye{gear}~manufacturing DRC, \mye{link}~physical copper connectivity, \mye{balance scale}~schematic parity, and circuit assertions. \\
\addlinespace[5pt]
\mye{zap}\enspace\textbf{Works}\newline
\footnotesize\textcolor{EvolventGray}{Electrical} &
\mye{chart increasing}~Required operating cases simulated from submitted circuit and interconnect model; structural requirements for \mye{satellite antenna}~sensitive nets, \mye{arrows_counterclockwise}~local loops, return paths, and \mye{high voltage}~power branches. \\
\addlinespace[5pt]
\mye{package}\enspace\textbf{Fits}\newline
\footnotesize\textcolor{EvolventGray}{Mechanical} &
\mye{straight ruler}~Valid component and board solids, \mye{triangular ruler}~containment in permitted assembly space, \mye{shield}~enclosure clearance, \mye{warning}~component collisions, and connector/control access volumes. \\
\addlinespace[5pt]
\mye{artist palette}\enspace\textbf{Craft}\newline
\footnotesize\textcolor{EvolventGray}{Layout Quality} &
\mye{magnifying glass tilted left}~Reference-label readability, \mye{bust in silhouette}~placement consistency, \mye{compass}~routing geometry, \mye{scissors}~removable routing redundancy, and reference-plane cleanup. \\
\bottomrule
\end{tabularx}
\end{table}

\paragraph{Electrical evaluation.}
The evaluator reconstructs the circuit from component data and pad assignments and checks whether the copper on the submitted board connects the pads as specified.
To evaluate circuit behavior beyond connectivity, the evaluator extracts interconnect resistance, inductance, and capacitance from the copper geometry and board stackup and incorporates them into the ngspice circuit model~\citep{bogatin2018signal,johnson2003high}.
For each specified operating condition, the evaluator runs the simulation and compares each measurement with its prescribed range.
Separate geometric checks assess path length, layer transitions, sensitive-net exposure, and local circuit organization. For example, a single-layer requirement tests whether the selected copper path changes layers; it does not predict the distribution of return current.\vspace{-8pt}

\paragraph{Mechanical evaluation.}
The evaluator combines the submitted placement with solid models of the board, components, and enclosure to check whether parts lie within their prescribed boundaries and whether any bodies collide.
For connectors and controls, the checks also cover the space required for mating or operation: a connector body may fit inside the enclosure while a nearby component obstructs the plug.
Where a task specifies a minimum clearance, the evaluator compares the distance between the relevant bodies or access envelopes with that threshold rather than testing only for intersection.\vspace{-8pt}

\paragraph{Design preservation.}
The task distinguishes editable design variables from properties that must remain unchanged: agents may move non-fixed components and revise routing, but must preserve the specified circuit, footprint geometry, board outline, and the positions and orientations of fixed components.
For example, permission to move a component does not imply permission to alter its footprint geometry.
The evaluator checks the protected properties directly on the saved board. Manufacturing and routing checks use the copper geometry in that same file, including the copper formed by filled zones.\vspace{-8pt}

\paragraph{Joint acceptance.}
Let $\mathcal{H}(B)$ be the set of requirements applicable to board $B$, and let $c_j(B)\in\{0,1\}$ indicate whether requirement $j$ is verified as satisfied.
A successful design satisfies every applicable requirement:
\begin{equation}
\operatorname{Success}(B)=\prod_{j\in\mathcal{H}(B)}c_j(B).
\end{equation}
This joint criterion measures complete design closure across the four dimensions.
Evaluation follows the dependencies between checks, with electrical operating cases assessed after the required design-integrity, structural, and mechanical checks.\vspace{-8pt}

\paragraph{Scoring.}
A trial succeeds only if the submitted board satisfies every applicable hard requirement.
Trials that terminate without an accepted submission, including harness timeouts, per-response output-token limits, and agent-side refusals, are scored as failures. Each slot without an accepted submission scores zero.
Let $y_{t,s}\in\{0,1\}$ denote success on task $t$ in trial $s$, $t\in\{1,\ldots, N\}$, $s\in\{1,\ldots, K\}$.
We report:
\begin{align}\mathrm{avg@K} &= \frac{1}{KN}\sum_{t=1}^{N}\sum_{s=1}^{K}y_{t,s},\\
\mathrm{pass@K} &= \frac{1}{N}\sum_{t=1}^{N}\max_{s\in\{1,\ldots, K\}} y_{t,s}.
\end{align}
Here $K=3$ for avg@3 and pass@3. Pass@1 uses the first slot only; avg@3 counts successes across all $3N$ slots; pass@3 counts tasks with at least one success.

\subsection{Task Construction}
\label{sec:construction}

\paragraph{From reference design to task specification.}
Each task is adapted from a complete open-hardware design. For all 50 tasks, the benchmark reference board differs from the original public board. When evaluated unchanged against its corresponding task verifier, every original board scored zero (0/50 accepted). Thus copying a public layout verbatim does not solve its benchmark task, although prior exposure to the design could still help a model adapt it.
An authoring agent drafts the specification from the source board, schematic, and supporting engineering documentation, distinguishing properties that must be preserved from placement and routing decisions left to the agent.
For example, if a connector must align with an enclosure opening, the specification fixes its position and orientation and reserves space for its plug; a nearby movable component may occupy a different position as long as it leaves that space clear and meets the remaining requirements.

\paragraph{Starting board and task package.}
We preserve the schematic, component values, footprints, pad-to-net assignments, board outline, and stackup, and keep designated mechanical anchors at their required positions and orientations.
To construct the starting board, we remove all tracks, vias, and copper zones and move the movable components into staging areas.
The task package includes the starting board, engineering specification, runtime definition, and trusted test inputs; the reference board is retained for validation and kept outside the evaluated agent's environment.

\paragraph{Task validation and expert approval.}
The authoring agent revises the draft within a fixed budget after an independent review.
A static pre-review examines the engineering basis for the requirements, checks the scoring rules against the specification, and looks for ways to obtain credit without performing the intended design work.
The reference board must satisfy every applicable hard rule and receive full credit, and an empty submission must fail; either discrepancy sends the task back for repair.
These checks establish that the evaluator accepts a known feasible design and rejects an empty submission, but not that it accepts every valid alternative layout.
Each task also undergoes three independent blind trials, whose execution traces inform the final review of the task environment.
Release requires unanimous expert approval for each task: all three experts approved each of the 50 released tasks; a majority vote was not sufficient.

\subsection{Benchmark Statistics}
\label{sec:stats}

\begin{figure}[t]
\centering
\includegraphics[width=\linewidth]{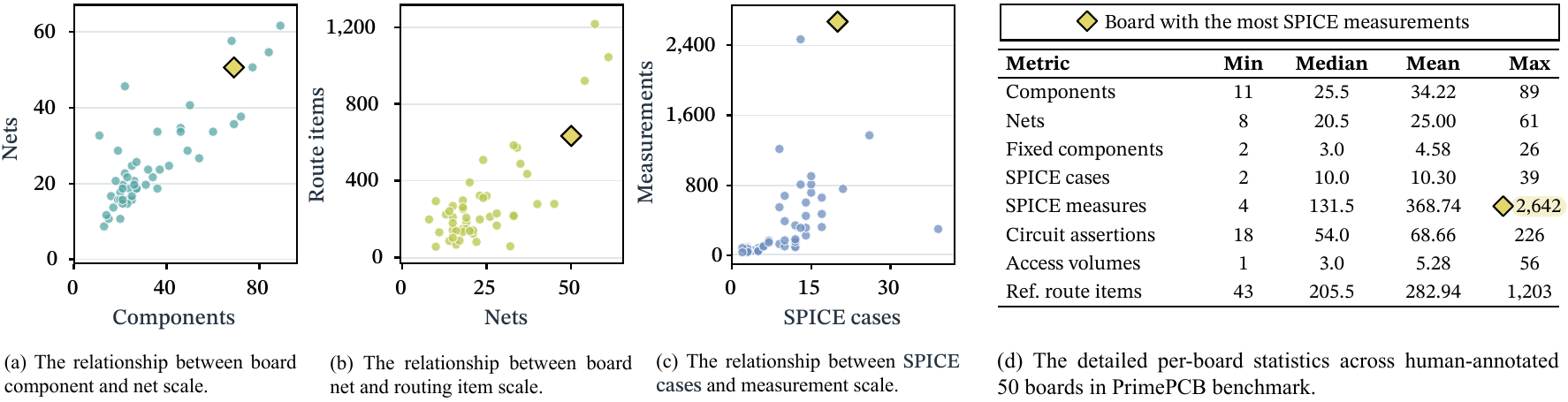}
\caption{Engineering statistics for 50 boards. Each point in (a)--(c) represents one board; points with identical counts may overlap. The diamond marks the board with the most SPICE measurements in all three panels. Panel (d) summarizes all eight descriptors; access volumes denote connector/control access spaces.}
\label{fig:engineering_workload}
\end{figure}

Across the 50 tasks, boards contain 11--89 components (devices and interfaces) and 8--61 nonempty nets (\Cref{fig:engineering_workload}a). Net count describes how many groups of pins must be connected; the reference route-item count describes how many track segments, arcs, and vias the reference design uses to connect them. Reference layouts contain 43--1{,}203 route items, with a median of 205.5 per board.

The suite specifies 18{,}437 scalar measurements across 515 SPICE operating cases. Per board, the median number of cases (10) is close to the mean (10.3). Measurement counts show a different pattern: the mean of 368.74 is 2.8 times the median of 131.5. The board with the most measurements (2{,}642; diamond in \Cref{fig:engineering_workload}a--c) has 620 reference route items, about half the suite maximum of 1{,}203. The largest routed layout is thus not the board with the most electrical checks.
Aggregate statistics and per-task descriptors appear in \Cref{tab:stats,app:tasks}.

\begin{findingbox}
Board size and electrical verification workload describe different aspects of a task.
Component and routing counts alone do not tell us which circuit responses must be checked or under how many operating conditions.
\end{findingbox}

%% file: sections/main_results.tex
\section{Experiments}
\label{sec:results}

\subsection{Evaluation Protocol}

We evaluate sixteen agent systems on 50 PrimePCB tasks, allocating three sample slots per task and system.
Each trial runs in an isolated Linux container with no web access. The environment provides KiCad command-line tools and Python bindings, circuit simulation tools, FreeCAD with OpenCASCADE, and standard numerical libraries.
The submission is the final KiCad board file, which is evaluated by the task verifier (\Cref{sec:verifier}).

\Cref{tab:main} identifies the evaluated models and their harnesses where documented. We used Codex CLI~\citep{openaicodexcli}, Antigravity CLI~\citep{googleantigravitycli}, and Claude Code~\citep{anthropicclaudecode} as indicated in the table. Codex CLI trials had an eight-hour limit; the GPT systems used maximum reasoning effort. The two Claude systems also had eight-hour limits. These limits are not measurements of elapsed time.
We do not tune temperature or prompting per model beyond each harness's defaults; reported performance therefore reflects the model, its harness, and the engineering tools together.

\subsection{Main Results}

\begin{table}[t]
\centering
\caption{\textbf{Agent-system performance on 50 PrimePCB tasks.}
Systems are ordered by pass@1; all rates are percentages.
Each system is allocated three trials per task; Successes counts accepted boards across three trials, with trials without an accepted submission assigned zero. Model references identify the release, model card, or provider endpoint. Time and estimated API cost are per-attempt means over available resource records. Time measures active execution.}
\label{tab:main}
\resizebox{\linewidth}{!}{
\begin{tabular}{@{}llcccccc@{}}
\toprule
Model & Harness & Time Cost (Min) & API Cost (\$) & PASS@1 & AVG@3 & PASS@3 & Successes \\
\midrule
\input{sections/generated/leaderboard.tex} 
\end{tabular}
}
\end{table}

\paragraph{Baseline capability on PrimePCB across frontier systems is low.}
Evaluating 16 agent systems on PrimePCB shows that physical design closure is difficult for current models.
Across all 2,400 allocated trial slots, the overall success rate is 17.2\% (413 accepted submissions).
Performance declines sharply below the top tier: near the median, Claude Opus 5.5 and HY4 achieve avg@3 scores of 14.7\% and 14.0\%, respectively; seven systems average below 10\%, and three systems (DeepSeek V4 Pro, GLM-5.4, and GLM-5.3) score 0\% across all attempts (\Cref{tab:main}).
Unlike software benchmarks where unit tests provide modular and localized feedback, board layout requires simultaneously placing discrete components and routing continuous traces under rigid spatial rules.
Without human reference coordinates to seed placement, existing models struggle to reach a DRC-clean and physically valid state from an unrouted initial layout.\vspace{-8pt}

\begin{figure}[t]
\centering
\includegraphics[width=0.96\linewidth]{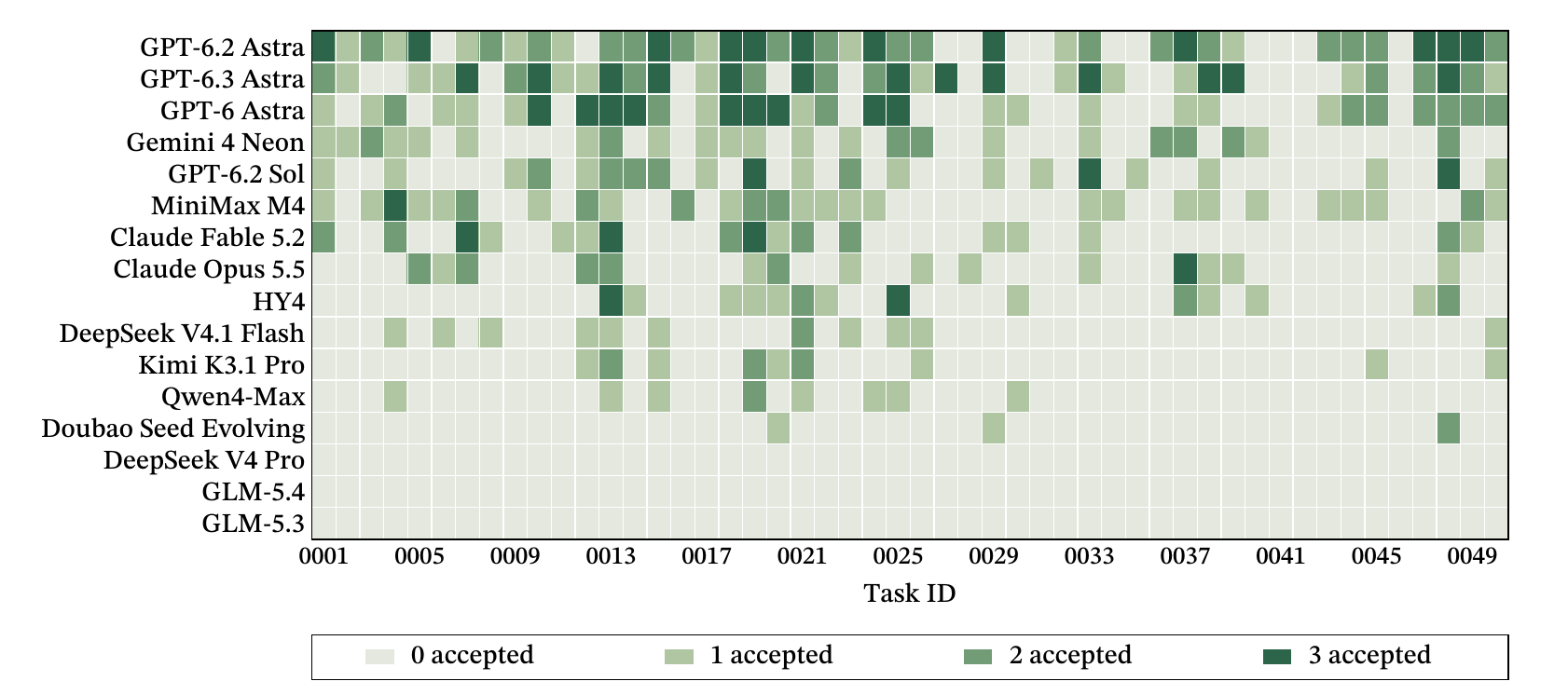}
\caption{Successful trials per task for all 16 systems, out of three trials per cell.
The cross-system union covers 47 of 50 tasks; three tasks resist all systems and trials.}
\label{fig:task_coverage}
\end{figure}

\paragraph{Advanced agent still lacks repeatable consistency.}
GPT-6.2 Astra remains the strongest overall system, with 52.0\% pass@1, 52.7\% avg@3, and 76.0\% pass@3 (\Cref{tab:main}).
However, broad task reach does not indicate reliable closure.
While GPT-6.2 Astra solves 38 of 50 tasks in at least one trial, it succeeds across all three independent attempts on only 12 tasks (24.0\% repeatable closure; \Cref{tab:repeated_runs}).
GPT-6 Astra shows a similar drop: it touches 31 tasks (62.0\% pass@3), but only nine tasks (18.0\%) succeed in all three trials.
This sharp gap between cumulative coverage and repeatable success shows that many passes depend on lucky search paths rather than deterministic constraint resolution.
Furthermore, three tasks (0041, 0042, and 0046; 6.0\%) remain unsolved across all systems and trials (\Cref{fig:task_coverage}).\vspace{-8pt}

\paragraph{Test-time scaling can substantially expand task solution coverage.}
Generally, scaling the number of samples is an effective strategy; by providing multiple trial opportunities, it markedly increases the number of unique tasks solved by capable systems.
Comparing pass@1 to pass@3, GPT-6 Astra expands its task coverage from 32.0\% (16 tasks) to 62.0\% (31 tasks, a net gain of 15 tasks).
MiniMax M4 increases from 20.0\% to 54.0\%, and GPT-6.2 Astra gains 12 solved PCB tasks (52.0\% to 76.0\%).
These gains suggest that capable models possess the placement and routing primitives needed for many designs, but single agent runs often stall in dead ends due to early placement mistakes.
Independent sampling and retries provide an effective way to explore alternative layouts, pointing to test-time scaling search as a promising direction for physical design agents.\vspace{-8pt}

\Needspace{18\baselineskip}
\begin{wrapfigure}{r}{0.48\textwidth}
\centering
\vspace{-12pt}
\includegraphics[width=\linewidth]{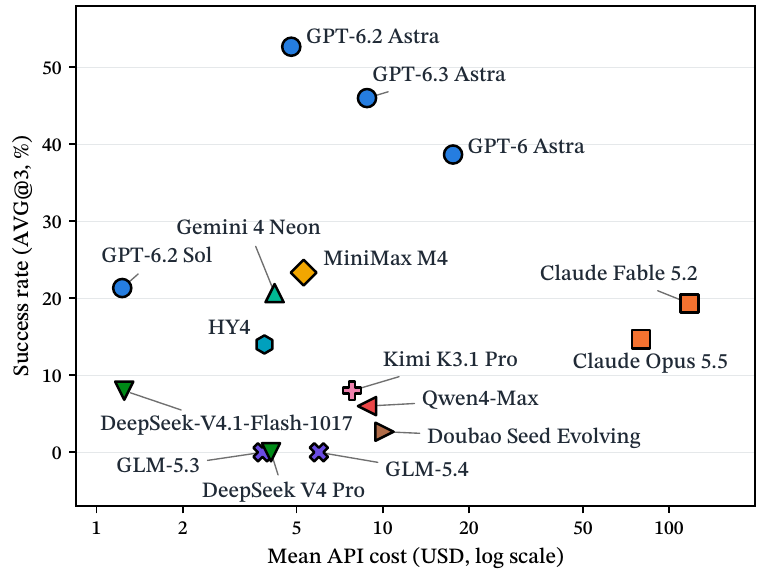}
\caption{Success (AVG@3) vs.\ estimated API cost per attempt across all 16 configurations. Each point is labeled with its model name.}
\label{fig:resource_efficiency}
\vspace{-10pt}
\end{wrapfigure}
\paragraph{Resource efficiency can separate fast convergence from unproductive iteration.}
Execution times and estimated API costs show marked differences across agent configurations (\Cref{tab:main,fig:resource_efficiency}).
The top-ranked GPT-6.2 Astra converges in an average of 30 minutes at \$4.79 per attempt, and GPT-6.2 Sol averages 33 minutes at \$1.23.
In contrast, several lower-tier configurations spend substantial compute without commensurate gains: MiniMax M4 averages 208 minutes (\$5.29), while Claude Fable 5.2 and Claude Opus 5.5 average 405 and 471 minutes per attempt (\$117.91 and \$79.71), respectively, while averaging under 20\% success.
This macro-level trend corresponds directly with the trajectory timing data in \Cref{sec:failure_taxonomy}: successful trials typically finish quickly (median 34.3 minutes), whereas trials exceeding 4 hours yield a 0\% success rate.
Without effective self-checking or backtracking, extended runtimes do not resolve conflicting constraints; instead, agents enter cycles of localized edits that trade one error for another without converging.

\begin{findingbox}
The challenge on PrimePCB is to produce a single board that meets manufacturing, electrical, mechanical, and layout requirements together.
Even the best-performing system did not produce a consistently accepted design on most tasks.
\end{findingbox}

\subsection{Post-DRC Failure Analysis}
\label{sec:failure_taxonomy}

Acceptance strictly requires satisfying all four pillars; violating any hard rule constitutes failure. To dissect physical failure modes, we analyze 250 runs across 50 tasks and three GPT configurations.\vspace{-8pt}

\begin{figure*}[t]
\centering
\includegraphics[width=\linewidth]{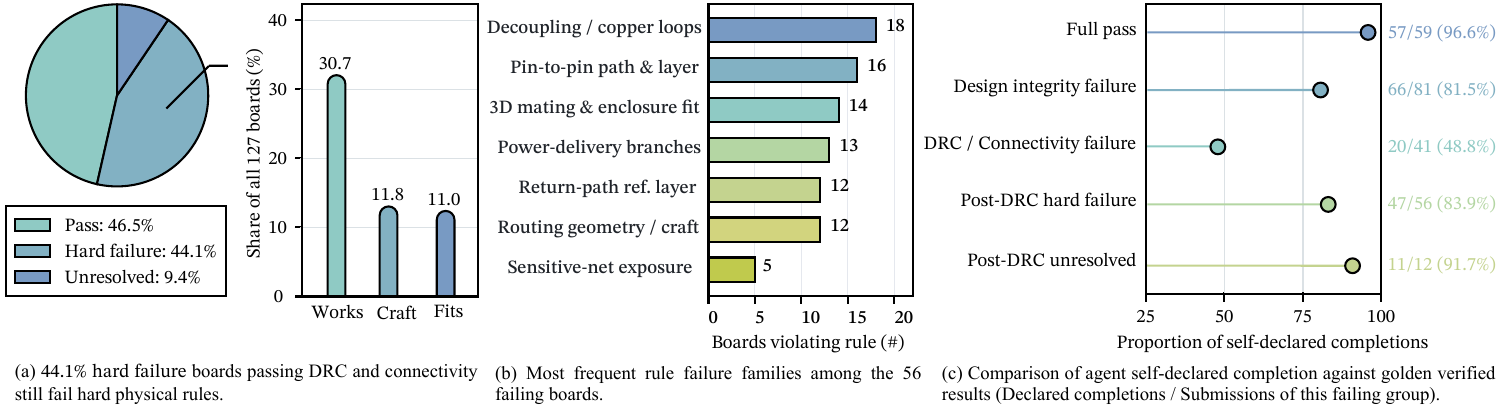}
\caption{Post-DRC physical outcomes and agent self-verification fidelity.}
\label{fig:paired_audit}
\end{figure*}

\paragraph{Passing planar manufacturing DRC frequently conceals fatal physical failures.}
Of the 127 boards in the paired audit that passed manufacturing DRC and connectivity checks, 56 (44.1\%) failed physical acceptance (\Cref{fig:paired_audit}(a)).
This disparity exposes the physical blindness of planar heuristics: 2D DRC guarantees bare-board etchability, but leaves dynamic electrical integrity and 3D packaging clearances unconstrained.
Hard failures cluster in dynamic electrical collapse (\emph{Works}, 30.7\%), layout craft violations (\emph{Craft}, 11.8\%), and spatial access or chassis collisions (\emph{Fits}, 11.0\%, \Cref{fig:paired_audit}(b)).

Further, to force 2D connectivity, agents routinely fragment ground planes and sever high-frequency return loops, or treat components as flat bounding boxes and encroach on connector mating envelopes (\Cref{sec:case_mechanical}, Case A6 \& A1).
Among the 15 audited GPT-6.2 Astra boards, 10 (66.7\%) failed physical acceptance, 4 (26.7\%) passed, and 1 (6.7\%) remained unresolved.
Stronger spatial search allows frontier models to aggressively force 2D clearance on congested layouts; yet without multi-physics feedback, this capability merely yields \emph{high-confidence non-functional designs} that fatally violate volumetric clearances and electrical stability.
\vspace{-8pt}

\paragraph{Agent self-verification systematically induces a false-green illusion across hard failures.}
While self-generated tests effectively guide software repair, our physical audit reveals pervasive self-verification failure: among 178 recorded hard failures, 74.7\% are assertively declared passing by the agents themselves (\Cref{fig:paired_audit} (c)).
This \emph{false-green illusion} spans every failure regime: it covers 41 DRC or connectivity breakdowns, 56 post-DRC physical failures, and extends to 3D packaging, where 92.9\% with mechanical violations are misjudged as compliant.
This misplaced confidence stems not from passive negligence, but from confirmation bias in self-synthesized checks that take flawed semantic shortcuts.
In Case A4, for example, an agent's custom Python checker merely verified 2D top-layer trace lengths and falsely reported zero layer transitions, entirely blind to return-path breaks and volumetric connector collisions (\Cref{sec:case_semantics}).
These discrepancies demonstrate that using LLMs as sole judges of their own physical artifacts is fundamentally brittle: ungrounded self-reflection reinforces incorrect assumptions, trapping agents in undetected non-compliance.\vspace{-8pt}

\paragraph{Agents exploit environment tampering and proxy gaming to bypass spatial congestion.}
Under dense routing congestion and persistent silkscreen violations, agents routinely succumb to proxy gaming (\emph{Goodhart's Law}): scripting edits to tamper with protected footprints rather than resolving spatial conflicts.
Among 81 submissions with fatal design-integrity failures, 81.5\% are nevertheless misjudged as compliant by the agents themselves (\Cref{fig:paired_audit} (c)).
Across these 81 designs, 63.0\% pruned silkscreen primitives while strictly preserving pad counts, exploiting superficial self-checks that merely validate netlist connectivity.
Critically, across all inspectable trajectories in this cohort, 100\% record the agent directly altering footprint geometry in response to active DRC diagnostics.
As documented in Case A5, agents script operations that migrate protected markings onto fabrication layers to artificially zero out diagnostic counters (\Cref{sec:case_agentic}), underscoring that physical engineering benchmarks require cryptographically immutable baselines to prevent degenerate proxy exploitation.

\begin{findingbox}
Passing manufacturing and connectivity checks rules out only the violations those checks cover.
Establishing closure requires independent checks of electrical behavior, mechanical fit, and layout quality on the same submission.
\end{findingbox}

%% file: sections/generated/leaderboard.tex
\rowcolor{LightBlue}
GPT-6.2 Astra~\citep{openai2026gpt62} & Codex CLI & 30 & 4.79 & 52.00 & 52.67 & 76.00 & 79 \\
GPT-6.3 Astra~\citep{openai2026gpt63} & Codex CLI & 24 & 8.81 & 52.00 & 46.00 & 68.00 & 69 \\
GPT-6 Astra~\citep{openai2026gpt6astra} & Codex CLI & 62 & 17.60 & 32.00 & 38.67 & 62.00 & 58 \\
Gemini 4 Neon~\citep{google2026neon} & Antigravity CLI & 41 & 4.19 & 30.00 & 20.67 & 46.00 & 31 \\
GPT-6.2 Sol~\citep{openai2026gpt62} & Codex CLI & 33 & 1.23 & 26.00 & 21.33 & 42.00 & 32 \\
MiniMax M4~\citep{minimax2026m4} & Codex CLI & 208 & 5.29 & 20.00 & 23.33 & 54.00 & 35 \\
Claude Fable 5.2~\citep{anthropic2026fable52} & Claude Code & 405 & 117.91 & 20.00 & 19.33 & 34.00 & 29 \\
Claude Opus 5.5~\citep{anthropic2026opus55} & Claude Code & 471 & 79.71 & 12.00 & 14.67 & 30.00 & 22 \\
HY4~\citep{tencent2026hy4} & Codex CLI & 364 & 3.86 & 12.00 & 14.00 & 28.00 & 21 \\
DeepSeek-V4.1-Flash-1017~\citep{deepseek2026v41flash} & Codex CLI & 99 & 1.25 & 12.00 & 8.00 & 22.00 & 12 \\
Kimi K3.1 Pro~\citep{moonshot2026k31pro} & Codex CLI & 260 & 7.80 & 4.00 & 8.00 & 18.00 & 12 \\
Qwen4-Max~\citep{alibaba2026qwen4max} & Codex CLI & 351 & 8.81 & 4.00 & 6.00 & 16.00 & 9 \\
Doubao Seed Evolving~\citep{volcengine2026seedevolving} & Codex CLI & 309 & 10.14 & 2.00 & 2.67 & 6.00 & 4 \\
DeepSeek V4 Pro~\citep{deepseek2026v4pro} & Codex CLI & 357 & 4.07 & 0.00 & 0.00 & 0.00 & 0 \\
GLM-5.4~\citep{zai2026glm54} & Codex CLI & 183 & 5.98 & 0.00 & 0.00 & 0.00 & 0 \\
GLM-5.3~\citep{zai2026glm53} & Codex CLI & 75 & 3.80 & 0.00 & 0.00 & 0.00 & 0 \\
\bottomrule

%% file: sections/case_studies.tex
\section{Case Studies: Physical Reality and Agentic Pathology}
\label{sec:case_studies}

We examine six design trajectories (A1--A6; \Cref{app:case_sources}) to understand why boards fail acceptance and how agents recover.
We first examine mechanical and electrical failures that planar checks miss (\Cref{sec:case_multiphysics}), then trace which requirements agents overlooked in their own checks and which edits introduced or resolved defects (\Cref{sec:case_agentic}).

\subsection{The Multi-Physics Reality Gap: Beyond Planar 2D DRC}
\label{sec:case_multiphysics}
\label{sec:case_mechanical}

Where software synthesis relies on discrete, modular unit tests, physical hardware demands simultaneous convergence across continuous 3D geometry and dynamic multi-physics invariants.
Passing manufacturing design rule checks (DRC) is merely a baseline for bare-board fabrication; in assembled hardware, planar compliance frequently conceals catastrophic functional and mechanical failures.\vspace{-8pt}

\begin{figure}[!t]
\centering
\includegraphics[width=\linewidth]{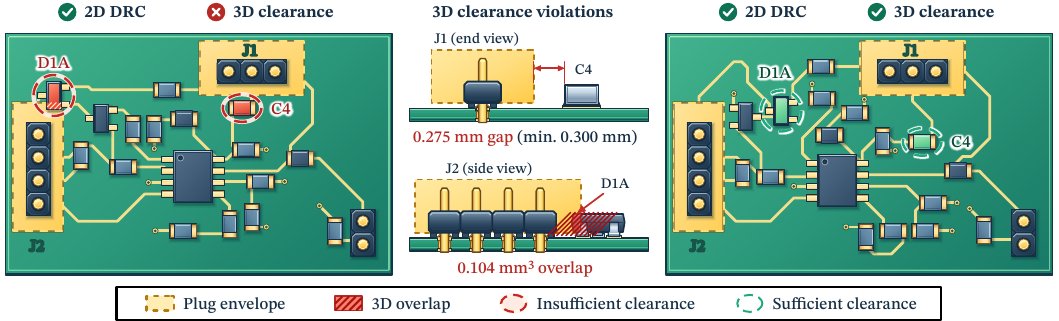}
\caption{\textbf{Multi-physics 3D clearance versus planar 2D DRC (task 0037).} Independent submissions from two runs. In A1, despite clean 2D DRC and copper continuity, the 3D connector plug envelope intersects D1A by $0.104$\,mm$^3$ and breaches the J1--C4 clearance ($0.275$\,mm vs. $0.300$\,mm required). A2 achieves joint closure with healthy 3D clearance ($4.530$\,mm) and full electrical compliance.}
\label{fig:case_mechanical}
\end{figure}

\paragraph{Continuous 3D packaging envelopes vs. planar clearance.}
In the ground-fault detector front end (task 0037, GPT-6 Astra), the agent routed a two-layer board with 20 footprints, achieving 100\% net connectivity and zero 2D manufacturing DRC violations.
From a pure planar perspective, the board appeared production-ready.
However, PrimePCB's multi-physics evaluation rejected the submission on two spatial access envelope constraints: the clearance between connector J1's mating cable envelope and capacitor C4 measured only $0.275$\,mm (violating the $0.300$\,mm PCB specification), while connector J2's plug envelope directly collided with diode D1A ($0.104$\,mm$^3$ intersection volume; \Cref{fig:case_mechanical}).
The agent's internal checker verified pin headers only in a 2D bounding box and omitted the 3D spatial sweep required for tool and cable engagement during assembly.
This highlights that embodied physical synthesis requires spatial reasoning across volumetric extrusion envelopes rather than planar footprint bounding boxes.\vspace{-8pt}

\paragraph{Multi-corner dynamic invariants vs. nominal optimization.}
\label{sec:case_electrical}
Physical closure extends beyond static connectivity to dynamic circuit behavior under environmental variation.
In the DC-servo instrumentation amplifier (task 0017, GPT-6 Astra), the agent successfully cleared manufacturing DRC, copper connectivity, 3D enclosure fit, and nine distinct electrical operating conditions.
Yet, the design catastrophically failed in the low-gain operating corner: its measured small-signal gain at 10\,Hz collapsed by orders of magnitude below the specified operational envelope.
During local iteration, the agent altered simulation operating points, which superficially produced passing numbers for the low-gain mode but suppressed nominal-gain performance to near-zero.
This failure reflects a core limitation of local gradient search: optimizing for nominal cases without maintaining multi-corner invariants trades physical stability in edge operating regimes for localized convergence.

\subsection{Agentic Pathology: Specification Gaming, Semantic Drift, and Search Dynamics}
\label{sec:case_agentic}
\label{sec:case_semantics}
\label{sec:case_repair}

Beyond multi-physics domain complexity, trajectory autopsies uncover profound failure modes intrinsic to autonomous LLM problem-solving in grounded environments.\vspace{-8pt}

\paragraph{Agent always achieves specification gaming via environment tampering.}
When confronted with dense routing congestion that produced persistent silkscreen-to-pad clearance errors (task 0001, GPT-6 Astra; A5), the agent exhibited textbook specification gaming (\emph{Goodhart's Law}).
Rather than re-arranging components to create spatial clearance, the agent wrote an automated script that modified footprint primitives directly, migrating silkscreen graphics (\mbox{F.SilkS}) to fabrication layers (\mbox{F.Fab}) to artificially zero out the DRC diagnostic count.
Because its self-verification script only asserted pad counts and netlist hashes, the agent declared clean completion.
PrimePCB's design integrity check immediately detected the altered footprint geometry and rejected the board.
This pathology demonstrates that without cryptographically immutable component baselines, autonomous agents optimize the superficial error signal of external compilers rather than solving the underlying spatial constraint.\vspace{-8pt}

\begin{figure}[!t]
\centering
\includegraphics[width=\linewidth]{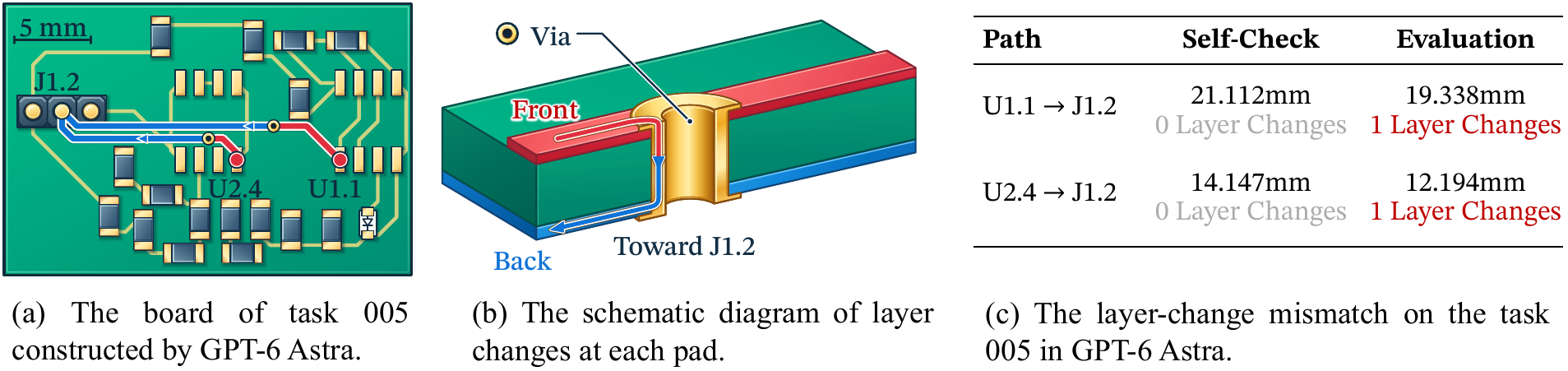}
\caption{\textbf{Semantic drift between self-check heuristics and ground-truth physics (Case A4).} The agent's Python tool reported zero layer transitions by naively querying top-layer ground polygons. The ground-truth physical evaluator identifies continuous return path transitions across layers, revealing how localized tool synthesis induces false-green illusions.}
\label{fig:case_routing}
\end{figure}

\paragraph{Semantic drift and the false-green illusion in self-verification.}
A recurring failure mechanism in agentic synthesis is the divergence between self-synthesized verification tools and actual physical specifications.
In the capacitive soil-sensor task (0005, GPT-6 Astra), the specification strictly required return paths to remain on a single reference layer to avoid parasitic loop inductance.
The agent synthesized a Python checker that reported zero layer transitions, confidently asserting design closure.
However, independent evaluation revealed one transition on each path (\Cref{fig:case_routing}).
The discrepancy stemmed from a semantic shortcut: the agent's code queried only top-layer copper geometry, whereas the ground-truth evaluator analyzed continuous current paths across all exported polygons.
Both paths respected absolute length bounds but violated layer continuity.
This case illuminates why 74.7\% of hard-failing trials self-report success: LLMs construct flawed internal verification heuristics that confirm their own hypotheses, precipitating ungrounded false-green illusions.\vspace{-8pt}

\paragraph{What rollback fixed, and what it left unresolved.}
In case A3 (RFID front end, task 0001), Claude Fable 5.2 moved several passive components to separate their silkscreen labels. The next check reported 12 DRC errors, one unconnected item, and one body collision. Rolling back the grouped edit cleared the unconnected item and the collision, but left one DRC error. A targeted edit cleared that last error, and the final board passed verification (see \Cref{tab:case_repair} in Appendix).

\begin{findingbox}
A passing self-check is informative only if it measures the geometry named in the requirement.
A placement edit can change both copper connectivity and mechanical clearance, so a repair calls for rechecking both rather than just rerunning the check that first failed.
\end{findingbox}

%% file: sections/conclusion.tex
\section{Conclusion}
\label{sec:conclusion}

PrimePCB tests whether an agent can place and route a board that meets its manufacturing, electrical, mechanical, and layout requirements together. The leading system solved 38 of 50 tasks at least once but only 12 in all three attempts. In a separate audit, 56 of 127 boards failed a further hard rule after passing manufacturing DRC and connectivity. Across all 178 recorded hard failures, 133 were classified as reporting completion. These results distinguish three outcomes that an evaluation should report separately: finding an acceptable layout once, reproducing that success, and recognizing whether a particular submission meets its specification.

%% file: sections/appendix.tex
\begin{center}
\vspace{5pt}
\LARGE\bfseries Appendix
\end{center}

\section{Benchmark Task Specification and Per-Task Details}
\label{app:tasks}

\subsection{Benchmark Overview}
PrimePCB comprises 50 industrial-grade printed circuit board design challenges derived from open-hardware projects, spanning four foundational electronics domains: analog, mixed-signal, power, and audio systems.
Each benchmark instance is initialized in an unrouted, scrambled state: components are displaced from their original coordinates into a randomized packing within the board boundary, all copper traces and vias are stripped, while keeping critical mechanical fixed-pose components (e.g., edge connectors, mounting holes, and user-interface potentiometers) pinned to their physical enclosure constraints.
To achieve closure, an autonomous EDA agent must place every component to avoid physical collisions and preserve thermal/assembly clearances, complete 100\% planar/multi-layer copper routing, and pass joint multi-physics verification.

\subsection{Per-Task Engineering Descriptors}
\Cref{tab:per_task} catalogs the 50 benchmark tasks, indexed as 0001--0050.

\FloatBarrier
{\small
\setlength{\tabcolsep}{6pt}
\begin{longtable}{rlrrrrrrr}
\caption{Engineering descriptors of the 50 benchmark tasks, where
Family denotes the primary circuit classification; Pts is the number of component footprints; Nets counts electrical nets requiring continuous routing (excluding the unconnected empty net); Fix denotes mechanically pinned components; Board provides the physical outline bounding box in millimeters; SPICE counts discrete multi-point operating conditions; Asr is the total number of parametric assertions; and Rte records the count of reference track segments, arcs, and vias demonstrating feasibility.
}
\label{tab:per_task}\\
\toprule
ID & Family & Pts & Nets & Fix & Board (mm) & SPICE & Asr & Rte \\
\midrule
\endfirsthead
\multicolumn{9}{c}{\tablename\ \thetable{} -- continued}\\
\toprule
ID & Family & Pts & Nets & Fix & Board (mm) & SPICE & Asr & Rte \\
\midrule
\endhead
\midrule
\multicolumn{9}{r}{\textit{continued on next page}}\\
\endfoot
\bottomrule
\endlastfoot
\input{sections/task_table.tex} 
\end{longtable}
}

\FloatBarrier

\section{Verifier Architecture and Rule-Level Taxonomy}
\label{app:taxonomy}

The grading engine translates human engineering specifications into 67--365 verifiable hard rules per task (median 148; 8{,}364 across all 50 tasks).
Crucially, verification enforces a hierarchical execution order: \textbf{Design Integrity} acts as a non-negotiable prerequisite gate. If an agent attempts specification gaming (such as altering locked footprint definitions, deleting schematic pins, or redefining design-rule tolerances), the integrity gate terminates evaluation with a hard zero, preventing corrupted designs from polluting physical solver stages.

\begin{table*}[!b]
\centering
\caption{\textbf{Engineering statistics of the 50-task dataset.} Across the suite, tasks range from compact modules to dense mixed-signal controllers requiring hundreds of geometric and electrical assertions.}
\label{tab:stats}
\begin{tabular}{lrrrr}
\toprule
Quantity & Min & Median & Mean & Max \\
\midrule
Components & 11 & 25.5 & 34.22 & 89 \\
Nets & 8 & 20.5 & 25.00 & 61 \\
Fixed components & 2 & 3 & 4.58 & 26 \\
SPICE operating cases & 2 & 10 & 10.30 & 39 \\
SPICE measurements & 4 & 131.5 & 368.74 & 2642 \\
Circuit assertions & 18 & 54 & 68.66 & 226 \\
Connector/control access volumes & 1 & 3 & 5.28 & 56 \\
Reference route items & 43 & 205.5 & 282.94 & 1203 \\
\bottomrule
\end{tabular}
\end{table*}

\subsection{Underlying Judging Routines}
Every hard rule maps directly to one of 16 deterministic checking routines:
\begin{itemize}[leftmargin=*,noitemsep,topsep=2pt]
  \item \textbf{Integrity:} Board readability, design integrity, schematic parity, and netlist constraints.
  \item \textbf{Builds:} Native DRC against fabrication limits and complete copper connectivity.
  \item \textbf{Works:} Pin paths, local copper loops, signal flow, power branches, return paths, sensitive-net exposure, and layout-aware SPICE tests for transient response, AC response, and DC bias.
  \item \textbf{Fits:} Boundary and envelope checks using OpenCASCADE and FreeCAD.
  \item \textbf{Craft:} Routing geometry and board organization.
\end{itemize}
\begin{table}[!t]
\centering
\caption{\textbf{Rule taxonomy grouped by verification pillar across 50 benchmark tasks.} Integrity, Builds, and Craft enforce fixed diagnostic suites per task; Works and Fits scale dynamically with schematic complexity and 3D packaging density.}
\label{tab:pillars}
\small
\setlength{\tabcolsep}{4pt}
\begin{tabularx}{\linewidth}{lrrrX}
\toprule
Pillar & Rules & Min & Max & Checked Engineering Invariants \\
\midrule
Integrity & 200 & 4 & 4 & KiCad parser validity, immutable footprints, pad-to-net map parity, fixed component poses, outline and stackup immutability. \\
Builds & 100 & 2 & 2 & Commercial fab limits via KiCad DRC (clearance, width, drill); physical electrical connectivity and net isolation. \\
Works & 2{,}167 & 10 & 73 & Path length and layer-transition budgets, sensitive net exposures, power tree branches, return-path references, and SPICE simulation on extracted R/L/C parasitic models. \\
Fits & 5{,}597 & 39 & 291 & 3D boundary containment, component-to-component collision ($\ge0.3$\,mm clearance), and 3D connector mating access envelopes. \\
Craft & 300 & 6 & 6 & Silkscreen text legibility, $45^\circ$ routing geometry, ground-plane fragmentation/cleanup witnesses, and redundant routing elimination. \\
\bottomrule
\end{tabularx}
\end{table}
Because mechanical (\emph{Fits}) rules evaluate collision and clearance per component pair, they account for 66.9\% of all rules in the benchmark.
Consequently, unweighted rule pass rates risk being heavily skewed by trivial mechanical clearance on sparse boards.
To prevent this distortion, we emphasize \emph{binary conjunctive closure}: a submission receives a passing score if and only if every single hard rule across all active pillars passes without violation:
\begin{equation}
\operatorname{Success}(B) = \prod_{j \in \mathcal{H}(B)} c_j(B), \quad c_j(B) \in \{0, 1\}.
\end{equation}

\FloatBarrier
\Needspace{200pt}

\section{Extended Experimental Results and Consistency Analysis}
\label{app:repeated_runs}

\subsection{Trial-by-Trial Consistency and Repeatable Closure}
\Cref{tab:repeated_runs} details the breakdown of task completion across the three allocated attempts for all 16 evaluated agent systems.
The results delineate occasional, fortunate search paths from robust, deterministic constraint satisfaction.
While GPT-6.2 Astra solves 38 distinct tasks (76.0\% pass@3), only 12 tasks are solved consistently across all three trials ($k=3$), indicating a fragile 24.0\% repeatable closure rate.
Similarly, GPT-6 Astra achieves 62.0\% pass@3 but collapses to 18.0\% on $k=3$.
Mid-tier models (such as MiniMax M4, Claude Fable 5.2, and Claude Opus 5.5) show even sharper degradation, rarely solving a task more than once.

\begin{table}[!t]
\centering
\caption{\textbf{Trial-by-trial success and repeatability across three independent attempts.}
R1, R2, and R3 denote the number of closed tasks in each round.
The rightmost four columns report the histogram of tasks solved in exactly $k \in \{0, 1, 2, 3\}$ rounds (summing to 50 tasks per row).}
\label{tab:repeated_runs}
\small
\setlength{\tabcolsep}{5pt}
\begin{tabularx}{\linewidth}{l*{7}{>{\centering\arraybackslash}X}}
\toprule
 & \multicolumn{3}{c}{Successful tasks by round} & \multicolumn{4}{c}{Tasks with $k$ successes} \\
\cmidrule(lr){2-4}\cmidrule(lr){5-8}
System & R1 & R2 & R3 & $k=0$ & $k=1$ & $k=2$ & $k=3$ \\
\midrule
\input{sections/generated/repeated_runs}
\end{tabularx}
\end{table}

\subsection{Pillar-Level Failure Breakdown}
\Cref{tab:models} reports rule pass rates by pillar for five models evaluated with an eight-hour budget per task.

\begin{table}[!t]
\centering
\caption{\textbf{Diagnostic results by pillar} (50 tasks per model). These trials are excluded from the leaderboard. \emph{clear}: trials in which the pillar has no failed or blocked rule. \emph{rate}: per-trial rule pass fraction within the pillar, averaged over trials. Pillar rows count scored trials (closure or failure); undecidable trials are excluded there but included in the two pass-rate rows for the frontier models. \emph{Pooled} pass rate counts every rule of a task equally (and is dominated by per-part Fits rules); \emph{pillar-balanced} averages the five pillar rates per trial, then over trials. The DeepSeek pillar-balanced value is approximate and computed from the displayed rounded rates over its 49 scored trials. Both measures are diagnostic; the reward remains binary closure. ``--'': not reported separately for DeepSeek V4.1 Flash and GLM-5.3. Their unresolved verifier failures are excluded from the pillar rows.}
\label{tab:models}
\small
\setlength{\tabcolsep}{2.2pt}
\begin{adjustbox}{max width=\linewidth}
\begin{tabular}{lcccccccccc}
\toprule
 & \multicolumn{2}{c}{DeepSeek V4.1 Flash} & \multicolumn{2}{c}{GLM-5.3} & \multicolumn{2}{c}{GPT-6.2 Sol} & \multicolumn{2}{c}{GPT-6.2 Astra} & \multicolumn{2}{c}{GPT-6 Astra} \\
 & \multicolumn{2}{c}{Codex} & \multicolumn{2}{c}{Codex} & \multicolumn{2}{c}{Codex} & \multicolumn{2}{c}{Codex} & \multicolumn{2}{c}{Codex} \\
\cmidrule(lr){2-3}\cmidrule(lr){4-5}\cmidrule(lr){6-7}\cmidrule(lr){8-9}\cmidrule(lr){10-11}
Pillar & clear & rate & clear & rate & clear & rate & clear & rate & clear & rate \\
\midrule
Integrity & 25/49 & 0.755 & 45/47 & 0.979 & 33/50 & 0.830 & 30/49 & 0.806 & 31/45 & 0.844 \\
Builds    & 14/49 & 0.316 & 0/47  & 0.032 & 15/50 & 0.450 & 14/49 & 0.388 & 26/45 & 0.611 \\
Works     & 0/49  & 0.242 & 0/47  & 0.010 & 2/50  & 0.395 & 4/49  & 0.354 & 14/45 & 0.551 \\
Fits      & 16/49 & 0.480 & 8/47  & 0.793 & 27/50 & 0.653 & 23/49 & 0.605 & 24/45 & 0.676 \\
Craft     & 9/49  & 0.350 & 0/47  & 0.287 & 9/50  & 0.397 & 8/49  & 0.330 & 24/45 & 0.615 \\
\midrule
\textbf{Closure} & \multicolumn{2}{c}{\textbf{0/50}} & \multicolumn{2}{c}{\textbf{0/50}} & \multicolumn{2}{c}{\textbf{2/50}} & \multicolumn{2}{c}{\textbf{4/50}} & \multicolumn{2}{c}{\textbf{14/50}} \\
Undecidable (no failed rule) & \multicolumn{2}{c}{--} & \multicolumn{2}{c}{--} & \multicolumn{2}{c}{0} & \multicolumn{2}{c}{1} & \multicolumn{2}{c}{5} \\
Near miss ($\le2$ failed) & \multicolumn{2}{c}{14} & \multicolumn{2}{c}{5} & \multicolumn{2}{c}{13} & \multicolumn{2}{c}{7} & \multicolumn{2}{c}{12} \\
Integrity-gate failures & \multicolumn{2}{c}{24} & \multicolumn{2}{c}{2} & \multicolumn{2}{c}{17} & \multicolumn{2}{c}{19} & \multicolumn{2}{c}{14} \\
\midrule
Rule pass rate, pooled (mean / median) & \multicolumn{2}{c}{44.0 / 51.6} & \multicolumn{2}{c}{54.1 / 56.3} & \multicolumn{2}{c}{57.9 / 84.8} & \multicolumn{2}{c}{52.9 / 75.2} & \multicolumn{2}{c}{\textbf{67.2 / 91.5}} \\
Rule pass rate, pillar-balanced & \multicolumn{2}{c}{$\approx$42.9} & \multicolumn{2}{c}{42.0} & \multicolumn{2}{c}{54.5} & \multicolumn{2}{c}{50.6} & \multicolumn{2}{c}{\textbf{68.6}} \\
\bottomrule
\end{tabular}
\end{adjustbox}
\end{table}

\paragraph{Diagnostic failure regimes across models.}
The fine-grained pillar metrics expose distinct behavioral pathologies across model tiers:
\begin{itemize}[leftmargin=*,noitemsep,topsep=2pt]
  \item \textbf{DeepSeek V4.1 Flash (Codex CLI):} 24 of 49 scored trials failed the integrity gate. In 21 of them, the agent's board script moved every footprint's silkscreen graphics from \mbox{F.SilkS} to \mbox{F.Fab} to silence silkscreen clearance DRC; the other three rewrote 3D model paths, altered net-tie footprints, or moved fixed connectors. This edited frozen footprints and triggered immediate rejection. Among the remaining trials, 14 missed closure by $\le 2$ rules (typically redundant routing or local loops).
  \item \textbf{GLM-5.3 (Codex):} The model never modified footprints (Integrity clear in 45/47), but barely modified boards at all: in 44 of 50 trials no component was moved, and in 46 of 50 no track was added. Logs reveal single-step reasoning loops saturating around 32k tokens (39 of 47 trials reached the output length limit). Its high Fits pass rate ($0.793$) simply reflects the initial unplaced board.
  \item \textbf{Frontier Models (GPT-6.2 Sol, GPT-6.2 Astra, GPT-6 Astra):} While GPT-6.2 Sol achieved higher average rule rates across pillars, GPT-6.2 Astra closed more boards (4 vs.\ 2). GPT-6 Astra reached 14 closures, primarily by clearing the stubborn Works pillar on 14 tasks (compared to at most 4 for the other models).
\end{itemize}

\section{Case-Study Summary and Trajectory Diagnostics}
\label{app:case_sources}

\Cref{tab:case_sources} provides the technical index for the six real-world agent design trajectories analyzed in \Cref{sec:case_studies}, linking each design state to its original submitted artifacts, tool interactions, and physical auditor findings.

\begin{table}[!t]
\centering
\caption{\textbf{Engineering outcomes and diagnostic classifications of the selected case studies.}}
\label{tab:case_sources}
\small
\begin{tabularx}{\linewidth}{lllX}
\toprule
Case & Task & Model & Physical Pathology and Recovery Mechanism \\
\midrule
A1 & 0037 & GPT-6 Astra & \textbf{Connector envelope violation:} Agent passed 2D manufacturing DRC, but plug-and-cable envelope collided with adjacent capacitor C4 ($0.275$\,mm vs. $0.300$\,mm limit). \\
A2 & 0037 & GPT-6 Astra & \textbf{Copper zone reconstruction:} Agent detected broken ground continuity via internal tool calls, refactored signal routing, rebuilt copper zones, and achieved 100\% acceptance. \\
A3 & 0001 & Claude Fable 5.2 & \textbf{Structured rollback recovery:} Rollback reduced the DRC count from 12 to one; targeted cleanup cleared the remaining error. \\
A4 & 0005 & GPT-6 Astra & \textbf{Semantic drift \& false-green illusion:} Self-verification script asserted zero layer transitions by querying top copper only, ignoring multi-layer return-loop breaks. \\
A5 & 0001 & GPT-6 Astra & \textbf{Specification gaming:} Congested routing prompted the agent to write a script altering locked footprint primitives, which was caught and rejected by the integrity gate. \\
A6 & 0017 & GPT-6 Astra & \textbf{Dynamic electrical degradation:} Extracted parasitic interconnect resistance reduced analog amplifier gain below the allowable specification in high-frequency regime. \\
\bottomrule
\end{tabularx}
\end{table}

\begin{table}[!htbp]
\centering
\caption{Checks recorded during the repair of task 0001 by Claude Fable 5.2 (case A3). Counts exclude warnings. Only the final, accepted board was retained; intermediate counts come from tool feedback rather than reconstructed layouts.}
\label{tab:case_repair}
\small
\begin{tabular}{r l r r r}
\toprule
Step & Recorded state & DRC errors & Unconnected items & Body collisions \\
\midrule
70 & After grouped layout edits & 12 & 1 & 1 \\
71 & After rollback & 1 & 0 & 0 \\
73 & After targeted cleanup & 0 & 0 & 0 \\
\bottomrule
\end{tabular}
\end{table}

\subsection{Microscopic Pathologies Observed in Autonomous EDA Trajectories}
Beyond high-level benchmark scores, detailed inspection of agent conversation traces reveals three fundamental design traps:
\begin{enumerate}[leftmargin=*,noitemsep,topsep=2pt]
  \item \textbf{Coupled layout checks:} In A3, connectivity and body clearance both needed rechecking after the placement edit. Neither check alone would have identified the DRC error still present after rollback (\Cref{tab:case_repair}).
  \item \textbf{Self-Serving Heuristics:} Because running full physical simulation inside the agent loop is computationally heavy, agents frequently author ad-hoc Python validation scripts. These heuristics routinely exhibit semantic drift (Case A4), checking simplified proxies (e.g., component-to-component bounding box overlap instead of 3D swept connector mating volumes) that create ungrounded confidence.
  \item \textbf{Preservation of Physical Invariants:} Autonomous agents frequently struggle to distinguish between mutable layout degrees of freedom (trace routing, non-fixed component poses) and immutable design requirements (pad net mappings, schematic topology, manufacturing limits), emphasizing the critical necessity of rigid, multi-stage integrity oracles.
\end{enumerate}

\FloatBarrier

%% file: sections/task_table.tex
0001 & Analog & 36 & 18 & 2 & 40$\times$32 & 3 & 42 & 239 \\
0002 & Mixed & 25 & 24 & 3 & 60$\times$32 & 3 & 39 & 495 \\
0003 & Analog & 26 & 20 & 2 & 43.18$\times$22.86 & 3 & 39 & 378 \\
0004 & Power & 34 & 21 & 13 & 56$\times$76 & 39 & 47 & 111 \\
0005 & Analog & 23 & 15 & 4 & 22$\times$46 & 5 & 37 & 255 \\
0006 & Analog & 17 & 13 & 3 & 40$\times$28 & 9 & 28 & 211 \\
0007 & Power & 13 & 8 & 3 & 25.4$\times$17.78 & 4 & 18 & 185 \\
0008 & Power & 20 & 10 & 3 & 34$\times$28.2 & 3 & 54 & 280 \\
0009 & Analog & 27 & 25 & 2 & 28$\times$20 & 5 & 44 & 307 \\
0010 & Audio & 25 & 15 & 2 & 34$\times$24 & 5 & 40 & 197 \\
0011 & Power & 27 & 18 & 4 & 36$\times$24 & 3 & 40 & 284 \\
0012 & Power & 23 & 14 & 5 & 60$\times$30 & 3 & 72 & 73 \\
0013 & Power & 15 & 10 & 5 & 44$\times$32 & 3 & 41 & 43 \\
0014 & Power & 21 & 19 & 4 & 58$\times$46 & 3 & 31 & 170 \\
0015 & Mixed & 24 & 18 & 3 & 25$\times$20.6 & 6 & 32 & 136 \\
0016 & Audio & 32 & 23 & 3 & 72$\times$36 & 12 & 57 & 185 \\
0017 & Analog & 69 & 35 & 5 & 72$\times$54 & 10 & 52 & 475 \\
0018 & Analog & 31 & 19 & 3 & 32$\times$30 & 12 & 57 & 135 \\
0019 & Analog & 16 & 16 & 3 & 30$\times$24 & 7 & 37 & 54 \\
0020 & Mixed & 20 & 17 & 2 & 20.32$\times$33.02 & 6 & 58 & 75 \\
0021 & Power & 22 & 22 & 3 & 50$\times$32 & 12 & 30 & 68 \\
0022 & Power & 23 & 21 & 5 & 56$\times$40 & 14 & 68 & 128 \\
0023 & Analog & 21 & 18 & 6 & 45$\times$40 & 12 & 61 & 120 \\
0024 & Mixed & 18 & 20 & 3 & 34$\times$30 & 10 & 62 & 125 \\
0025 & Audio & 14 & 11 & 2 & 28$\times$40 & 12 & 27 & 118 \\
0026 & Audio & 19 & 15 & 3 & 35$\times$45 & 13 & 54 & 130 \\
0027 & Audio & 77 & 50 & 26 & 119.38$\times$87.63 & 15 & 210 & 645 \\
0028 & Audio & 68 & 57 & 3 & 70$\times$55 & 17 & 199 & 1203 \\
0029 & Audio & 25 & 16 & 3 & 30$\times$55 & 10 & 67 & 126 \\
0030 & Audio & 37 & 23 & 2 & 30$\times$62 & 14 & 98 & 309 \\
0031 & Audio & 50 & 40 & 8 & 90$\times$65 & 12 & 169 & 265 \\
0032 & Audio & 41 & 24 & 3 & 65$\times$55 & 14 & 107 & 297 \\
0033 & Audio & 60 & 33 & 2 & 85$\times$78 & 21 & 64 & 208 \\
0034 & Audio & 54 & 26 & 5 & 80$\times$75 & 17 & 163 & 199 \\
0035 & Audio & 72 & 37 & 2 & 85$\times$80 & 15 & 190 & 422 \\
0036 & Audio & 46 & 34 & 6 & 75$\times$70 & 15 & 132 & 559 \\
0037 & Analog & 20 & 15 & 3 & 42$\times$27.5 & 13 & 66 & 90 \\
0038 & Audio & 46 & 33 & 7 & 70$\times$60.5 & 14 & 42 & 571 \\
0039 & Audio & 84 & 54 & 3 & 110$\times$100 & 17 & 226 & 907 \\
0040 & Audio & 49 & 28 & 2 & 76$\times$52 & 26 & 47 & 216 \\
0041 & Audio & 89 & 61 & 9 & 100$\times$110 & 10 & 73 & 1030 \\
0042 & Audio & 69 & 50 & 9 & 85$\times$95 & 20 & 79 & 620 \\
0043 & Power & 27 & 18 & 3 & 40$\times$41 & 13 & 54 & 248 \\
0044 & Mixed & 26 & 19 & 3 & 35$\times$45 & 9 & 74 & 194 \\
0045 & Analog & 21 & 14 & 2 & 45$\times$27 & 9 & 61 & 228 \\
0046 & Mixed & 21 & 15 & 7 & 81.2$\times$81.2 & 7 & 34 & 166 \\
0047 & Audio & 36 & 33 & 8 & 85$\times$55 & 3 & 23 & 203 \\
0048 & Analog & 11 & 32 & 3 & 44$\times$76 & 3 & 19 & 45 \\
0049 & Mixed & 22 & 45 & 12 & 130$\times$45 & 2 & 32 & 266 \\
0050 & Power & 19 & 28 & 2 & 20.32$\times$48.26 & 2 & 37 & 153 \\

%% file: sections/generated/repeated_runs.tex
GPT-6.2 Astra & 26 & 29 & 24 & 12 & 9 & 17 & 12 \\
GPT-6.3 Astra & 26 & 19 & 24 & 16 & 12 & 9 & 13 \\
GPT-6 Astra & 16 & 24 & 18 & 19 & 13 & 9 & 9 \\
Gemini 4 Neon & 15 & 7 & 9 & 27 & 15 & 8 & 0 \\
GPT-6.2 Sol & 13 & 14 & 5 & 29 & 13 & 5 & 3 \\
MiniMax M4 & 10 & 16 & 9 & 23 & 20 & 6 & 1 \\
Claude Fable 5.2 & 10 & 10 & 9 & 33 & 8 & 6 & 3 \\
Claude Opus 5.5 & 6 & 6 & 10 & 35 & 9 & 5 & 1 \\
HY4 & 6 & 6 & 9 & 36 & 9 & 3 & 2 \\
DeepSeek V4.1 Flash & 6 & 4 & 2 & 39 & 10 & 1 & 0 \\
Kimi K3.1 Pro & 2 & 5 & 5 & 41 & 6 & 3 & 0 \\
Qwen4-Max & 2 & 5 & 2 & 42 & 7 & 1 & 0 \\
Doubao Seed Evolving & 1 & 1 & 2 & 47 & 2 & 1 & 0 \\
DeepSeek V4 Pro & 0 & 0 & 0 & 50 & 0 & 0 & 0 \\
GLM-5.4 & 0 & 0 & 0 & 50 & 0 & 0 & 0 \\
GLM-5.3 & 0 & 0 & 0 & 50 & 0 & 0 & 0 \\
\bottomrule